\documentclass[10pt,twocolumn,letterpaper]{article}
\usepackage[pagenumbers]{cvpr}
\usepackage[T1]{fontenc}
\definecolor{cvprblue}{rgb}{0.21,0.49,0.74}
\usepackage[pagebackref,breaklinks,colorlinks,allcolors=cvprblue]{hyperref}

\def\confName{CVPR}
\def\confYear{2027}

\title{Photorealism Is Overrated: Cheap 2.5D Synthesis Matches\\Path-Traced Rendering for SKU Recognition from Thumbnails}
\author{Balakumaran Nandagopal\\Snap2Insight\\{\tt\small balakumaran.nandagopal@snap2insight.com}}

\begin{document}
\maketitle

\begin{abstract}
A new product reaches the shelf with a pack-shot thumbnail and no labelled shelf images. We study how to train a
stock-keeping-unit (SKU) classifier from that thumbnail alone, and how much rendering realism the task needs. The
answer is very little. Our synthesis is deliberately cheap: the thumbnail's silhouette becomes a thin mesh, simplex
noise crumples it, and Blender's real-time rasteriser renders it under a few lights and rotations, in about 0.1
seconds per image and with no product-specific 3D model. On a benchmark of 190 salty-snack SKUs photographed on real
retail shelves, a small DINOv3 classifier trained only on this synthetic data, without real images, reaches 84.5\%
top-1, against 70.0\% for 2D augmentation of the thumbnail and 74.3\% for cut-paste compositing. The controlled
comparison is the one in the title: the same crumpled sheets, poses, lights and backgrounds rendered once with the
rasteriser and once with a path tracer give classifiers that differ by 0.1 points, well inside the spread between
training seeds. A path-traced shelf scene built on a bag mesh takes about five times longer to render and does no
better. What does move accuracy in this sim-to-real setting is the training recipe: augmentation and a mixup loss are
worth several points each, far more than photorealism. Measured against labelled data, the renders are worth more than
one real shelf crop per SKU and less than five, and they still help when five are available. We release the code, both
datasets (thumbnails, renders and real shelf crops) and the predictions of every run.

\smallskip\noindent{\urlstyle{same}\footnotesize\raggedright
Code: \href{https://github.com/snap2insight/sku-render-bench}{\nolinkurl{github.com/snap2insight/sku-render-bench}}\\
Data: \href{https://huggingface.co/datasets/snap2insight/sku-transfer-chips}{\nolinkurl{huggingface.co/datasets/snap2insight/sku-transfer-chips}}\\
\phantom{Data: }\href{https://huggingface.co/datasets/snap2insight/sku-transfer-cleaning}{\nolinkurl{huggingface.co/datasets/snap2insight/sku-transfer-cleaning}}\par}
\end{abstract}

\section{Introduction}

Retail image recognition has an unusual supply problem. A grocery category holds hundreds of stock-keeping units
(SKUs), assortments change every few weeks, and each new SKU must be recognised on the shelf from the first day it
appears. Collecting and labelling shelf crops for every new product is slow and has to be repeated per retailer.
What does exist for almost every product on the day it launches is a \emph{pack shot}: a clean, front-facing
thumbnail published by the brand or the retailer.

The usual proposal for closing the gap between a pack shot and a shelf photo is to raise the realism of synthetic
training data: build or scan a 3D model of the product, place it in a rendered store, and path-trace the
result~\cite{mata2022standardsim,yao2023training,borkman2021unity}. This works, but it needs a mesh for every
product shape. Bags of chips are easy; a category such as household cleaning contains trigger sprays, bottles,
jars, wipes canisters, gloves and scrub pads, and sourcing a mesh for each shape is the expensive part of the
pipeline. If a much cheaper renderer gets close to the photorealistic one, the cheap one wins in practice, because
its remaining weaknesses can be attacked with more views or more augmentation at almost no
cost.

This paper studies the opposite end of the cost scale. We take the thumbnail itself as the only asset. Its
silhouette is triangulated into a thin mesh, the mesh is displaced with simplex noise at two scales so that it
crumples like flexible packaging, and it is rendered with a real-time rasteriser under a handful of light
directions and small rotations in front of random textures. There is no product-specific geometry, no material
authoring and no scene; 55 views of a thumbnail take about 6 seconds on a single commodity GPU. Because the mesh is
derived from the silhouette, the same procedure applies unchanged to any product shape.

We ask how far this goes on a real problem, and we measure the answer against the alternatives a practitioner
would consider: training on the thumbnails with 2D augmentation only, 2D cut-paste compositing, the same renders
with the displacement switched off, a generic product mesh, a path-traced scene with image-based lighting and
shelf context, frozen foundation-model embeddings, and real labelled crops in increasing numbers.

\newpage
\paragraph{Contributions.}
\begin{itemize}\itemsep0pt
\item A shape-agnostic 2.5D synthesis procedure that turns one thumbnail into training images in seconds
(Section~\ref{sec:method}).
\item A controlled comparison across a realism ladder, including a rasterised and a path-traced set matched view for view, with a measurement of each set's
distance to real crops in feature space (Section~\ref{sec:exp}).
\item A measurement of what the synthetic images are worth in real labelled crops, and of how the two
combine (Section~\ref{sec:exp}).
\item A public benchmark for the setting: 190 SKUs with thumbnails, all render sets, and 17{,}959 real shelf crops
split by photo into a test half and a pool of real training crops, with code to regenerate every number in this paper; and a second, harder
real-world benchmark of 224 household-cleaning SKUs, released with its challenges catalogued: size variants,
turned cylinders and references that do not show the product as shelved
(Section~\ref{sec:apc}).
\end{itemize}

\section{Related Work}

\paragraph{Is photorealism needed?}
Domain randomisation trains on deliberately unrealistic renders whose nuisance factors are varied so widely that
the real world looks like one more variation~\cite{tobin2017domain,tremblay2018training}. For optical flow and
disparity, Mayer et al.\ found that realism of the training data matters less than its diversity~\cite{mayer2018makes};
for instance detection, pasting object cut-outs on random backgrounds is already
effective~\cite{dwibedi2017cut}, and rendered objects over real backgrounds can train a detector when the
pretrained feature extractor is kept fixed~\cite{hinterstoisser2019pretrained,hinterstoisser2019annotation}. The
evidence is not one-sided: physically based rendering has been reported to narrow the gap over randomisation
alone~\cite{denninger2019blenderproc,eversberg2021generating,zakharov2022photorealistic}. These studies
concern detection, pose or dense prediction of rigid objects. Fine-grained recognition among hundreds of
near-identical flexible packages has not been examined in this way.

\paragraph{Product recognition from reference images.}
Recognising shelf products from one studio image per product is a long-standing setting, with benchmarks that pair
\emph{in vitro} references with \emph{in situ} queries~\cite{merler2007recognizing,george2014recognizing}.
Tonioni et al.\ train an embedding from a single reference image per product using 2D augmentation and retrieve by
nearest neighbour~\cite{tonioni2018deep}; their follow-up adds a generative model that translates references
towards the shelf domain~\cite{tonioni2019domain}. Karlinsky et al.\ address recognition of thousands of
categories from a single example each~\cite{karlinsky2017fine}. Recent work fine-tunes large vision or
vision-language backbones on real shelf crops paired with catalogue
images~\cite{zhang2026bridging,srivastava2024retailklip}. Our 2D-augmentation and cut-paste arms correspond to the
first line of work; our frozen-embedding rows to the last.

\enlargethispage{\baselineskip}
\paragraph{Synthetic data for retail.}
Photorealistic store simulators and scanned product models have been used for change detection, checkout and
detection~\cite{mata2022standardsim,yao2023training,borkman2021unity,wei2019rpc}. Closest to our mechanism,
Strohmayer and Kampel texture simple geometry with a product image in Blender to synthesise supermarket scenes for
detection, and report that unpaired image translation towards the real domain improves
results~\cite{strohmayer2023domain}. We differ in the task (SKU-level classification from a thumbnail), in deriving
the geometry from the silhouette and deforming it, and in asking the reverse question: how little realism is
enough, measured against a rendering pipeline that does use a product mesh.

\section{Method}
\label{sec:method}

\paragraph{From thumbnail to mesh.}
A foreground matte
is taken from the thumbnail's own alpha channel when it has one and from a salient-object model~\cite{qin2020u2net}
otherwise. Let $\Omega$ be the matte. We sample up to 50 horizontal scan lines across the bounding box of
$\Omega$ and, on each, about 50 evenly spaced foreground pixels. The samples are scaled so the longer side of the
product spans 20 scene units, placed in the plane $y=0$, and triangulated with a Delaunay triangulation, keeping
only triangles that contain two consecutively sampled points, in practice neighbours on one scan line; this removes the long triangles that would
otherwise span concavities of the silhouette. Texture coordinates are the planar projection of the
vertices onto the thumbnail. The result is a flat sheet in the shape of the product, textured with its artwork.
No step depends on the product category.

\paragraph{Crumple.}
Each view displaces the vertices along the sheet normal by
\begin{equation}
d = s\left[w\,\big(n(x,z)+1\big)^{0.2} + (1-w)\,\big(n(\tfrac{x}{10},\tfrac{z}{10})+1\big)^{4}\right],
\end{equation}
where $n$ is a fixed 2D OpenSimplex noise field in $[-1,1]$, $w\sim\mathcal{U}(0.2,0.8)$ balances a
fine-grained term against a low-frequency bulge, and $s\in\{-1,+1\}$ chooses whether the sheet bulges towards or
away from the camera; $w$ and $s$ are drawn afresh for every view, so the relief of a sheet changes from view to view. With smooth shading this produces the folds, dents and specular bands of a filled bag.

\begin{figure*}[t]
\centering
\includegraphics[width=\textwidth]{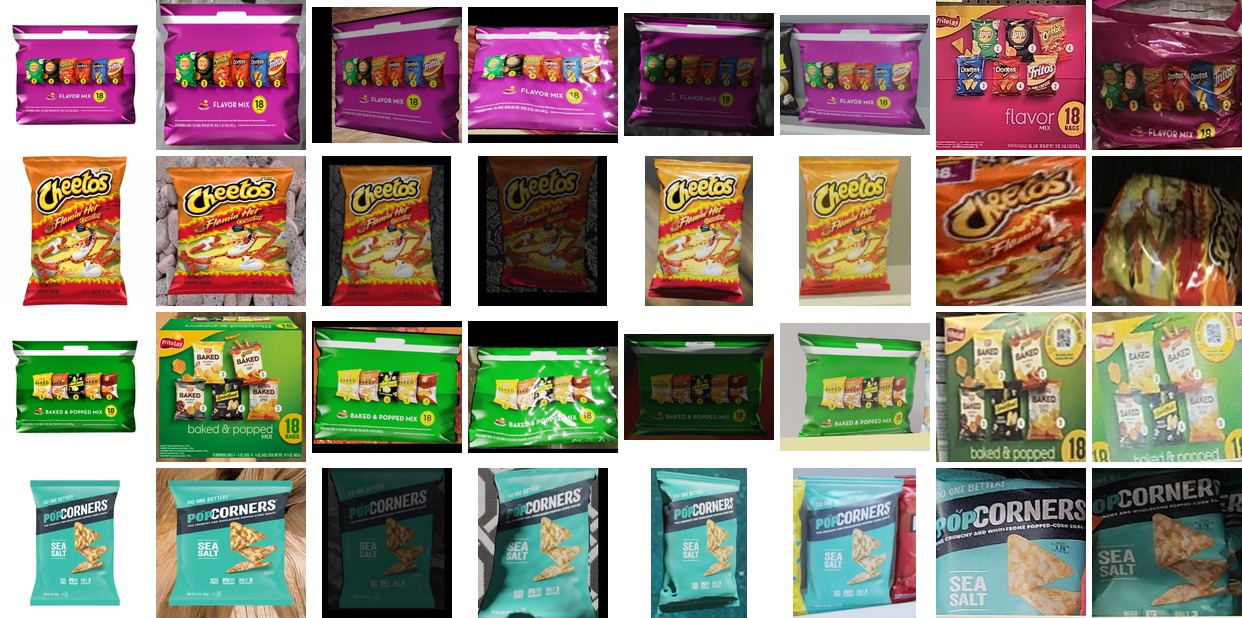}
\caption{One SKU per row. Columns, left to right: thumbnail; 2D cut-paste; flat silhouette sheet;
crumpled sheet (ours); generic bag mesh; path-traced shelf scene; two real shelf crops.
Rows one and three are multipacks sold both as a sack and as a carton; such SKUs have one thumbnail per pack design, and the render columns show one of them.}
\label{fig:ladder}
\end{figure*}

\paragraph{Views.}
The sheet has a single glossy material (principled BSDF, roughness 0.1). One directional light is tilted
$30^\circ$ from the vertical towards one of five azimuths between $-100^\circ$ and $100^\circ$. The sheet is rotated about
one axis at a time: $\{-30,-15,0,15,30\}^\circ$ of pitch or yaw, or $\{-3,0,3\}^\circ$ of roll, giving 11 distinct
poses and 55 views per thumbnail. A plane behind the sheet carries a random image from the Describable Textures
Dataset~\cite{cimpoi2014describing}. Views are rendered with Blender's real-time rasteriser (Eevee) and cropped to
the projected bounding box of the sheet. On a Tesla~T4, 55 views 384 pixels high
with 8 anti-aliasing samples take 6.4 seconds, including Blender start-up and mesh construction.
Figure~\ref{fig:ladder} shows examples.

\paragraph{Training.}
A classifier with one output per SKU is fine-tuned from a pretrained backbone on the rendered views. The recipe
was fixed before the experiments reported here (Section~\ref{sec:protocol}): DINOv3 ViT-S/16~\cite{simeoni2025dinov3} (21.6M
parameters), 2{,}000 steps of AdamW at batch size 64, learning rate $5\times10^{-5}$ for the backbone and ten times
that for the linear head, weight decay 0.05, label smoothing 0.1, $224\times224$ input. Each step adds the loss of a
mixup~\cite{zhang2018mixup} copy of the batch to the loss of the clean batch. Augmentation runs on the GPU and is
deliberately heavy: random resized crops down to 65\% of the area, perspective warps, flips and quarter turns,
Gaussian blur with a standard deviation of up to 5 pixels (9-tap kernel) on 60\% of images, and strong saturation and contrast jitter. A run takes
about 20 minutes on a Tesla~T4. No real shelf crop is used as a training example unless an experiment states a
number of real crops per SKU.

\section{Benchmark}
\label{sec:bench}

The benchmark is drawn from store audits of the salty-snacks aisle of a US grocery chain.
Shelf photos were crowdsourced.
Contributors used their own phones, so the photos span many devices.
Products were boxed and labelled with an in-house annotation tool, and every crop was reviewed by three annotators.

\paragraph{Classes and references.} There are 190 SKUs. Each has at least one front-facing thumbnail collected
from public retailer and brand product pages: 225 thumbnails in all, with two to four for 31 SKUs whose pack is
sold in more than one design. Fifteen SKUs are multipack cartons; the rest are bags.

\paragraph{Real crops and split.} The benchmark holds 17{,}959 labelled crops from 2{,}452 shelf photos. We split
it by photo, so that all crops of a photo fall on the same side. Photos are assigned greedily, rarest SKU first,
so that each SKU's crops are divided as evenly as its photos allow. The \emph{test half} has 8{,}987 crops from
1{,}224 photos; the other half, 8{,}972 crops from 1{,}228 photos, is the \emph{real-crop pool} from which the
experiments with real training data draw. No zero-real experiment trains on the pool. Three SKUs occur in a single
photo and appear only in the test half. The class distribution is long-tailed (a median of 28.5 test crops per SKU,
against 488 for the largest), so we report class-averaged accuracy next to top-1. The split is by photo, not by store visit:
two photos of the same shelf can fall on different sides.

\paragraph{Data hygiene.} One property of the raw data would silently distort results and is worth recording for
anyone reusing similar archives: the folders of real crops also contained renders from an earlier synthetic
run. We removed them by filename and confirmed the removal with an encoding fingerprint shared by all renders and
by no other file.

\section{Experiments}
\label{sec:exp}

\subsection{Protocol}
\label{sec:protocol}
The backbone, optimisation recipe, augmentation and synthesis settings were frozen before the experiments reported
here.
Every arm is trained with three seeds and evaluated once on the test half with the weights of the final step;
there is no checkpoint selection. The arms of the renderer comparison (the matched pair with both backbones and, with the main backbone, the
three arms at 14 images per SKU) received two further seeds after the first three had been scored, to narrow the
seed uncertainty; the three-seed and five-seed differences agree within 0.3 points. We report top-1 and class-averaged accuracy as the mean over seeds, with 95\%
confidence intervals from a bootstrap over test photos (2{,}000 resamples), and paired differences computed on the
same resamples. The bootstrap covers sampling of photos, not of training seeds. The standard deviation over seeds is below two
points for every zero-real arm of the final recipe and 2.6 for one real crop per SKU, so with three seeds a paired
difference under about one point should be read as within seed noise even when its photo interval excludes zero;
we give per-seed figures where a conclusion depends on them. Two repeats of a run with the same
seed on a Tesla~T4 differed by 0.04 points.

\paragraph{Arms.} \emph{Thumbnail}: the thumbnails with the 2D augmentation above. \emph{Cut-paste}: the matted
thumbnail composited on a random texture with a random margin~\cite{dwibedi2017cut}. \emph{Flat sheet}:
our renders with the displacement switched off. \emph{Crumple}: our method. \emph{Bag mesh}: the same lights,
poses, backgrounds and rasteriser, with the thumbnail projected onto a generic pillow-bag mesh scaled to the
thumbnail's aspect ratio and wrinkled by a displacement whose strength and scale are drawn per view. \emph{Path-traced scene}: the same bag mesh with a wrinkle bump map and a glossy film
material, on a shelf board in front of a back wall, between two neighbouring bags and behind a shelf-lip strip, lit
by one of 24 indoor environment maps and an area light (neighbours, strip and area light are each absent from a random share of views), viewed by a perspective camera and rendered with Cycles at
24 samples per pixel with denoising. This arm is our own implementation of the photorealistic recipe, not a
production digital-twin pipeline. Its 14 views of a thumbnail take 19 seconds on the same GPU, against 6.4 for 55 rasterised crumple views, so we rendered 14 views per thumbnail and compare it with the rasterised arms at 14 training images per SKU.
The mesh and scene arms use the bag mesh for every SKU, cartons included. \emph{Crumple, path-traced}: the
crumpled sheets of our method rendered with Cycles (24 samples per pixel, denoised) instead of the rasteriser,
on a list of 14 light and pose combinations drawn per thumbnail (10 to 14 distinct); \emph{crumple, matched raster} renders exactly that list
with the rasteriser. The two runs draw from the same random seed per thumbnail, so the two sets share geometry, poses, lights and background texture view for view.

\subsection{The realism ladder}

\begin{table*}[t]
\centering\small
\begin{tabular}{lrcccc}
\toprule
Training images (no real crops) & images & top-1 [95\% CI] & class-avg. & paired $\Delta$ [95\% CI] & KID \\
\midrule
\multicolumn{6}{l}{\emph{All views (55 per thumbnail); $\Delta$ against crumple}} \\
Thumbnail + 2D augmentation & 225 & 70.0 [68.7, 71.4] & 73.5 & $-14.5$ [$-15.2$, $-13.7$] & 0.267 \\
Cut-paste on textures & 12{,}375 & 74.3 [73.0, 75.6] & 77.8 & $-10.2$ [$-10.9$, $-9.4$] & 0.247 \\
Flat silhouette sheet & 12{,}375 & 80.3 [79.1, 81.5] & 84.0 & $-4.2$ [$-4.7$, $-3.6$] & 0.213 \\
Generic bag mesh & 12{,}375 & 81.5 [80.4, 82.7] & 85.2 & $-2.9$ [$-3.5$, $-2.4$] & 0.237 \\
Crumple (ours) & 12{,}375 & 84.5 [83.3, 85.5] & 86.8 & reference & 0.190 \\
\midrule
\multicolumn{6}{l}{\emph{14 images per SKU; $\Delta$ against crumple}} \\
Generic bag mesh & 2{,}660 & 80.0 [78.8, 81.2] & 84.0 & $-3.1$ [$-3.7$, $-2.6$] & \\
Path-traced shelf scene & 2{,}660 & 79.9 [78.7, 81.1] & 83.5 & $-3.2$ [$-3.8$, $-2.6$] & 0.181 \\
Crumple (ours) & 2{,}660 & 83.1 [82.0, 84.2] & 85.8 & reference & \\
\midrule
\multicolumn{6}{l}{\emph{Matched pair: identical sheets, poses and lights; $\Delta$ against the rasteriser}} \\
Crumple, path-traced & 2{,}989 & 83.4 [82.3, 84.5] & 86.1 & $+0.1$ [$-0.1$, $+0.3$] & 0.188 \\
Crumple, matched raster & 2{,}989 & 83.4 [82.3, 84.5] & 86.1 & reference & 0.187 \\
\bottomrule
\end{tabular}
\caption{Zero-real-crop SKU recognition on the test half: 8{,}987 real crops of 190 SKUs from 1{,}224 photos.
Means over seeds (three in the first block, five in the other two); intervals are 95\% photo-blocked bootstrap
intervals; $\Delta$ is a paired difference in top-1. KID (kernel Inception distance~\cite{binkowski2018demystifying}) is measured against crops of the real-crop pool in
DINOv3 ViT-B/16 feature space on up to 20 images per SKU from each set (lower is closer; real against real is 0.000).}
\label{tab:ladder}
\end{table*}

Table~\ref{tab:ladder} gives the main result. Three steps account for the gain of 14.5 points over training on the
thumbnail. Compositing on random backgrounds adds 4.3 points [3.7, 4.9]. Rendering the same silhouette as a lit
sheet under rotation adds 6.0 more [5.4, 6.6]; the sheet is flat, so this is the effect of shading, specular
highlights and perspective. Displacing the sheet adds another 4.2 [3.6, 4.7]. Crumple is also 2.9 points above
the generic bag mesh rendered with the same lights, poses and rasteriser [2.4, 3.5].

\paragraph{Rasteriser against path tracer, geometry fixed.} The last block of the table isolates the renderer.
The crumpled sheets are the same, view for view, in both arms; the 14 views of a thumbnail are rasterised in 3.6 seconds and
path-traced in 16, start-up included. Averaged over five seeds, the path-traced set is 0.1 points ahead [$-0.1$, $+0.3$]. Per-seed
differences run from $-1.0$ to $+0.6$; treating the five seeds as the sample gives $0.1\pm0.8$ (95\% $t$-interval).
The seed-to-seed spread of either arm (a standard deviation of about one point)
is several times the difference between the renderers. The comparison therefore excludes a renderer effect
larger than about one point, and shows none. The two sets are also equally far from real crops in feature
space (KID 0.188 and 0.187, a gap well inside the resampling spread of 0.003). With geometry held fixed, a physically based renderer adds nothing we can measure at this resolution.

\paragraph{Against a mesh-based scene.} At 14 training images per SKU, the generic bag mesh is 3.1 points below
crumple [2.6, 3.7] and the path-traced shelf scene 3.2 below [2.6, 3.8]. The scene and the
bag mesh it is built on are indistinguishable ($0.0$ [$-0.5$, $+0.5$]), although the scene takes about five times as long to render and has the lowest KID of all sets (0.181): being closer to real crops in feature space did not
make it better training data. We do not read this as evidence that realism hurts. The crumple arm differs from the
other two in geometry: its sheet follows each product's own silhouette, while the mesh arms wrap every product on one bag shape; all three vary their relief from view to view. The matched pair shows that the renderer is not what separates them. The claim the data support is
therefore narrow: on this task a category mesh, a material model, a scene and a path tracer buy nothing that
a displaced silhouette sheet does not buy more cheaply. The comparison is not confined to bags. The mesh
and scene arms render the 15 carton SKUs on a bag mesh, which could handicap them, but restricted to the 175 bag
SKUs the differences are unchanged ($-3.2$ [$-3.8$, $-2.6$] for the scene, $-3.1$ [$-3.6$, $-2.6$] for the mesh). A linear classifier separates every
synthetic set from real crops almost perfectly in the same feature space (cross-validated area under the ROC curve above 0.9999), so none of them is realistic in that stricter
sense.

\paragraph{A second backbone.} Renderer rankings could depend on the architecture, so we repeated the comparison
with NextViT-S~\cite{li2022nextvit}, a hybrid of convolutions and attention pretrained on ImageNet, with its own learning rate. On the matched
pair, path-traced crumple reaches 80.3 and rasterised 79.8 over five seeds. The difference of 0.5 points has a photo-bootstrap
interval of [0.2, 0.8], but per-seed differences run from $-0.8$ to $+1.8$ and the interval over seeds is
$0.5\pm1.3$, so we cannot distinguish it from seed noise; if there is an advantage for the path tracer on this backbone, it is
about half a point for four times the rendering time. The
bag mesh trails crumple at 14 images per SKU by 2.6 points [1.9, 3.2]. The path-traced scene behaves differently
here: it is 3.3 points above the bag mesh [2.6, 4.0], and against the two crumple sets it is 0.7 points above
the one sampled at 14 images per SKU [$-0.02$, $+1.4$] and 0.6 below the matched raster set [$-1.3$, $+0.1$] (three seeds). With this backbone the scene arm
reaches the level of the silhouette sheets, not beyond it; the design does not separate the contributions of scene context and materials.

\subsection{What are the renders worth in real crops?}

\begin{table}[t]
\centering\small
\begin{tabular}{lcc}
\toprule
Training set & top-1 [95\% CI] & class-avg. \\
\midrule
1 real crop / SKU & 37.4 [36.5, 38.3] & 43.2 \\
5 real crops / SKU & 88.2 [87.4, 88.9] & 88.7 \\
10 real crops / SKU & 93.8 [93.2, 94.4] & 92.5 \\
all real (mean 47 / SKU) & 96.4 [95.9, 96.8] & 94.2 \\
\midrule
Crumple, 0 real & 84.5 [83.3, 85.5] & 86.8 \\
Crumple + 1 real / SKU & 85.0 [84.2, 86.0] & 87.3 \\
Crumple + 5 real / SKU & 93.8 [93.2, 94.3] & 94.4 \\
Crumple + 10 real / SKU & 94.9 [94.4, 95.5] & 95.5 \\
\bottomrule
\end{tabular}
\caption{Renders against labelled real crops, test half, three seeds. Real crops are drawn from the real-crop
pool, whose photos are disjoint from the test photos; $k$ per SKU means up to $k$, since 17 SKUs have fewer than
five crops in the pool and three have none.}
\label{tab:real}
\end{table}

Table~\ref{tab:real} places the renders on a scale of labelled data. Training on renders alone is 47.0 points
above one real crop per SKU [45.9, 48.2] and 3.7 points below five [2.8, 4.6]. When renders and real crops are combined, each training image is drawn from either source with equal probability. Renders and real crops are
complementary where real crops are few: added to five real crops per SKU the renders are worth 5.6 points
[5.1, 6.1], and added to ten, 1.1 [0.8, 1.4]. A single real crop per SKU added to the renders does not change
top-1 measurably ($+0.6$ [$-0.1$, $+1.2$]). With all real crops the classifier reaches 96.4\%, which bounds what
any synthetic method can add when labelled data are plentiful; the setting of interest is the day a product
launches. The real-crop arms in the table use the recipe that was tuned for renders. Retuning it for real crops does not
change the ranking: we searched learning rate, training length, augmentation strength, flips and the mixup term
separately for each budget, selecting on pool crops not used for training. The best setting for one crop per SKU
(no mixup term) gives 42.4\% on the test half, still 42.0 points below the renders [41.0, 43.1]; the best for five
and ten give 88.1\% and 94.0\%, within 0.2 points of the table. Excluding the three SKUs without pool crops changes no top-1 entry of the table by more than 0.1.

\subsection{Small models and frozen foundation models}

\begin{table}[t]
\centering\small\setlength{\tabcolsep}{3.5pt}
\begin{tabular}{lrcc}
\toprule
Frozen backbone & params & thumbnail & crumple \\
 & & gallery & prototypes \\
\midrule
DINOv3 ViT-S/16 & 22M & 23.9 & 32.5 \\
DINOv3 ViT-B/16 & 86M & 25.2 & 38.1 \\
DINOv3 ViT-L/16 & 300M & 26.3 & 34.5 \\
CLIP ViT-B/16 & 86M & 67.7 & 66.0 \\
SigLIP~2 ViT-B/16 & 93M & 59.6 & 63.0 \\
SigLIP~2 ViT-L/16 & 316M & 67.1 & 72.6 \\
\midrule
DINOv3 ViT-S/16, fine-tuned & 22M & \multicolumn{2}{c}{\textbf{84.5}} \\
\bottomrule
\end{tabular}
\caption{Frozen image encoders without training, test top-1. Queries are assigned to the nearest thumbnail, or to
the nearest class prototype averaged over the crumple renders of each SKU. CLIP uses LAION-2B weights; the last row is fine-tuned on the crumple renders.}
\label{tab:frozen}
\end{table}

A natural question is whether a large pretrained encoder already solves the task without training.
Table~\ref{tab:frozen} matches test crops to thumbnails by cosine similarity of frozen embeddings.
Language-supervised encoders are strong: CLIP ViT-B/16~\cite{radford2021learning} reaches 67.7\%, close to
fine-tuning our small backbone on augmented thumbnails (70.0\%). Self-supervised DINOv3 features are poor at this
without adaptation (23.9\% to 26.3\%), although the same ViT-S becomes the best model in the paper once fine-tuned
on renders. The renders help most frozen encoders too: replacing the thumbnail gallery with class prototypes
computed from crumple renders adds 3 to 13 points for five of the six, and takes SigLIP~2
ViT-L/16~\cite{tschannen2025siglip} to 72.6\%. A 22M-parameter model fine-tuned on the renders is still 11.9
points above the best frozen encoder with fourteen times its parameters.

\subsection{What matters besides the renderer?}

\begin{table}[t]
\centering\small\setlength{\tabcolsep}{4pt}
\begin{tabular}{lccc}
\toprule
Test top-1 & crumple & scene & bag mesh \\
\midrule
Heavy aug.\ + mixup (final) & 83.9 & 80.5 & 80.7 \\
Heavy aug., no mixup & 80.2 & 74.2 & 75.5 \\
Mild aug., no mixup & 72.2 & 69.0 & 64.8 \\
\bottomrule
\end{tabular}
\caption{Renderer by training recipe, test half, seeds 0 to 2 in every cell (hence the small differences from
Table~\ref{tab:ladder}). Mild augmentation blurs 30\% of images instead of 60\%, up to a standard deviation of 3 pixels instead of 5,
roughly halves saturation and contrast jitter, adds a mild brightness jitter, and keeps the geometric transforms. The crumple
column is the matched raster set (2{,}989 images); the path-traced scene and the bag mesh have 2{,}660.}
\label{tab:aug}
\end{table}

\paragraph{Augmentation and mixup matter more than the renderer.} Table~\ref{tab:aug} crosses three render sets
with the training recipe. Removing the mixup term costs 3.7 to 6.3 points and weakening blur and colour
jitter a further 5.2 to 10.7, for every set including the path-traced one. The mixup term is an additional loss on a
second forward pass, so removing it also roughly halves the computation per step. Invariance engineering is therefore
part of any honest synthetic pipeline on this task, and it does not selectively rescue the cheap renderer:
crumple leads in every row.

\paragraph{Views per SKU.} Test accuracy with 5, 11, 14 and 28 crumple images per SKU is 82.7, 83.8, 83.6 and
84.0, against 84.5 for all 55 views of every thumbnail (seeds 0 to 2 throughout; the 14-image arm is 83.1 over five). A dozen views, under four seconds of rendering per thumbnail,
are within a point of the full set.

\paragraph{Noise drawn per view.} The crumple uses one noise field and varies only its sign and scale mix between
views. Drawing a new field for every view as well, with all else unchanged, does not help: it gives 83.9\%, 0.6
points below crumple [0.3, 0.9] and lower on each of three seeds.

\paragraph{Shelf-style augmentation.} Adding neighbour bleed, occluders and price tags to
the augmentation gives 85.3, $+0.8$ points over crumple alone [$+0.5$, $+1.1$], with per-seed gains of 0.4 to 1.4 and no change in class-averaged accuracy.

\subsection{Failure analysis}
Product names let us sort the errors of the crumple arm (15.5\% of test crops) by what the wrong answer was. In
24\% the prediction is the same product in another pack size, which typically differs from the truth only in physical scale
and a net-weight line, neither visible in a tight crop. In 46\% it is another product of the same brand and in
25\% a product of another brand; the rest involve SKUs without a product name. The classifier trained on all real
crops shows the same pattern at a quarter of the error rate: about a third of its errors are size variants and 12\% cross
brands.

\subsection{A harder real-world category: household cleaning}
\label{sec:apc}
To test the recipe away from the category it was tuned on, we built a second benchmark from all-purpose
cleaning products: 224 SKUs covering trigger and pour bottles, aerosol cans, wipes
canisters, cartons and shrink-wrapped multipacks, with one thumbnail per SKU, collected from retailer product
pages and listings, and 8{,}404 real crops from 2{,}990 photos. Photos were split in two by a hash of their identifier; one half (4{,}316 crops) serves as the validation set and as the
source of real training crops, the other (4{,}088 crops) is the test set, so every test photo is unseen. Flexible
bags are absent, most packs are rigid, and many are cylinders that shoppers leave turned on the shelf.

\begin{table}[t]
\centering\small\setlength{\tabcolsep}{4pt}
\begin{tabular}{lcc}
\toprule
Training set & SKU & size-merged \\
\midrule
Thumbnail + 2D augmentation & 33.8 & 49.2 \\
Cut-paste on textures & 40.8 & 56.2 \\
Flat silhouette sheet & 45.3 & 62.3 \\
Crumple & 45.4 & 62.3 \\
\midrule
Crumple, rasterised, 14 views & 45.8 & 62.7 \\
Crumple, path-traced, 14 views & 45.5 & 61.3 \\
\midrule
Adapted recipe (selected on validation) & 51.0 & 67.7 \\
\midrule
1 real crop / SKU & 35.3 & 50.4 \\
5 real crops / SKU & 72.4 & 89.7 \\
all real (mean 19 / SKU) & 83.2 & 95.6 \\
Crumple + 1 real / SKU & 59.0 & 78.0 \\
Crumple + 5 real / SKU & 73.1 & 90.6 \\
Adapted recipe + 1 real / SKU & 64.3 & 82.4 \\
\bottomrule
\end{tabular}
\caption{Household cleaning, 224 SKUs, 4{,}088 test crops from photos unseen in development; mean of three
seeds. All rows but the two adapted-recipe rows use the chip recipe unchanged. Size-merged accuracy counts a prediction as
correct if it is the same product in another size or pack count (31 groups covering 73 SKUs, fixed from product
names).}
\label{tab:apc}
\end{table}

Table~\ref{tab:apc} reports the chip recipe transferred without any change. Three findings carry over. Rendering
beats the 2D baselines: crumple is 11.5 points above thumbnail augmentation [10.3, 12.8] and 4.6 above cut-paste
[3.5, 5.7]. The renderer does not matter: at 14 views per SKU of the same sheets, path tracing is 0.3 points below rasterisation
[$-0.9$, $+0.2$] (the views are not matched one for one on this benchmark). And renders combine with scarce real data: one real crop per SKU alone
gives 35.3\%, the renders alone 45.4\%, and the two together 59.0\% (64.3\% with the adapted recipe below).

Two findings do not carry over. Crumpling adds nothing over the flat sheet ($0.0$ [$-0.7$, $+0.7$]); the packs
are rigid, so shape noise models nothing that happens on the shelf. And the absolute level is far lower than for
chips: the renders reach 45.4\% where five real crops per SKU reach 72.4\%, and add under a point once five are available.
Adapting the recipe on the validation set recovers part of the gap. Repaired mattes and keeping the aspect ratio of the crop with a padded input
add 4.4 points on the validation set (2.5 from the padding alone on identical renders), since a slim can and a wide tub of the same scent otherwise fill the same square, and
shelf-context augmentation with random downscaling adds 2 more; a sheet bent around a cylinder, a sheet wrapped on a cylinder and turned
about its axis, 336-pixel input and wider crop ranges change nothing (single runs each). The adapted recipe, which pools crumpled, flat and bent sheets, reaches 51.0\% on test
[49.3, 52.5].

What remains is information the thumbnail does not hold, and we list the challenges in order of size. Pack size is the largest: with size and pack-count
variants merged, crumple rises from 45.4 to 62.3 and the all-real classifier from 83.2 to 95.6, so even real data
cannot tell a 35-count canister from a 75-count one in a tight crop. Size still matters downstream: on-shelf
availability is reported per SKU, so exact-SKU accuracy remains our primary metric. The merged figure shows that
the classifier usually finds the right product and that the residual decision is among a handful of sizes, which a
deployed system can resolve outside the crop, for instance from shelf position (small sizes tend to sit on upper
shelves and large ones on the bottom), relative facing size or the price tag; we do not evaluate such rules here. Twelve SKUs have a thumbnail that does not
depict the shelf unit, six of them loose canisters shown for a shrink-wrapped multipack; removing them changes
crumple by 1.5 points. We attribute most of the rest to viewpoint. Aerosol cans are the extreme case, at 9\% from thumbnail
augmentation, 28\% with crumple, 44\% with the adapted recipe and 80\% with all real crops: the cans are slim, the
scents of one brand differ in a band of colour, and a can turned on the shelf shows a part of the label that no
pack shot contains. For this category the practical recipe is the renders plus a few real crops per SKU, and the
conclusion about renderers is unchanged: where a thumbnail-derived render falls short, it falls short for want of
views, not of realism.

\section{Limitations}
The chip benchmark covers one retailer, and the study two categories, with the path-traced scene arm on chips only; classification is closed-set, so recognising products
outside the catalogue is not addressed. The split is disjoint by photo but not by store visit. The path-traced arm is our own implementation at 24 samples per pixel with a generic bag
mesh; a production pipeline with scanned per-product meshes and artist materials may do better, at a per-product
cost this paper argues is hard to justify. On cleaning products one front thumbnail per SKU is not enough, and the adapted recipe there was
selected on labelled real crops. Transparent packaging, for which a thumbnail's appearance depends on what is
behind it, is untested.

\section{Conclusion}
For recognising packaged products from a thumbnail, the dimension of synthetic data that pays is cheap variation,
not physical fidelity. With geometry held fixed, a path tracer and a rasteriser give classifiers we cannot tell apart. A
silhouette, a noise field and a rasteriser, with heavy 2D augmentation, match or beat a mesh-based path-traced scene, depending on the backbone, at a
fifth of the rendering time and need no asset per package shape. The renders do not replace labelled data:
they sit between one and five real crops per SKU, and what they add to real crops shrinks from 5.6 points at five per SKU to 1.1 at ten.
On rigid products seen from many sides the renders alone classify about half of the test crops correctly, the renderer still makes
no difference, and a single real crop per SKU on top of the renders is worth more than either alone.

{\small
\bibliographystyle{ieeenat_fullname}
\bibliography{refs}
}
\end{document}